\documentclass{article}
\usepackage[utf8]{inputenc}
\usepackage[T1]{fontenc}
\usepackage[dvipsnames,table]{xcolor}
\usepackage{microtype,graphicx,booktabs}
\usepackage{amsmath,amsfonts,nicefrac}
\usepackage{mdframed,multirow,multicol,tabto,xspace,adjustbox,enumitem}
\usepackage{wrapfig,dblfloatfix,makecell,subcaption,footmisc,tcolorbox,float}
\usepackage{tabularx,arydshln,hhline,array,diagbox}
\usepackage{tikz}
\usetikzlibrary{arrows.meta}
\usepackage{hyperref}
\usepackage[accepted]{mlsys2025} 
\usepackage{etoolbox}
\makeatletter
\patchcmd{\printAffiliationsAndNotice}{\ \\ \Notice@String}{}{}{\PackageWarning{main}{MLSys notice not removed}}
\makeatother
\usepackage[algo2e,ruled,vlined,linesnumbered]{algorithm2e}
\usepackage{amsmath,amsfonts,bm}

\def\eqref#1{equation~\ref{#1}}
\def\1{\bm{1}}

\DeclareMathAlphabet{\mathsfit}{\encodingdefault}{\sfdefault}{m}{sl}
\SetMathAlphabet{\mathsfit}{bold}{\encodingdefault}{\sfdefault}{bx}{n}

\usepackage{url}

\definecolor{nldgreen}{HTML}{E8F5E9}
\hypersetup{pdfsubject={},pdfauthor={}}

\newcommand{\METHOD}{TriAD}

\newif\ifdraftnotes
\draftnotestrue

\mlsystitlerunning{TriAD: A Tri-Mode Autoregressive-Diffusion Language Model}

\begin{document}
\twocolumn[
\mlsystitle{TriAD: A Tri-Mode Autoregressive-Diffusion Language Model}
\mlsyskeywords{Diffusion Language Model}
\mlsyssetsymbol{equal}{*}
\begin{mlsysauthorlist}
\mlsysauthor{Yong Liu}{gatech,equal}
\mlsysauthor{Yeonjoon Jung}{gatech,equal}
\mlsysauthor{Xiaoyou Wu}{gatech}
\mlsysauthor{Yuxuan Lou}{nus}
\mlsysauthor{Duc Hoang}{apple}
\mlsysauthor{Ajay Jaiswal}{apple}
\mlsysauthor{Fatih Ilhan}{apple}
\mlsysauthor{Han-Byul Kim}{apple}
\mlsysauthor{Lauren Hannah}{apple}
\mlsysauthor{Richa Dixit}{apple}
\mlsysauthor{Minsik Cho}{apple}
\mlsysauthor{Cho-Jui Hsieh}{ucla}
\mlsysauthor{Yingyan (Celine) Lin}{gatech}
\end{mlsysauthorlist}
\mlsysaffiliation{gatech}{Georgia Institute of Technology}
\mlsysaffiliation{apple}{Apple}
\mlsysaffiliation{nus}{National University of Singapore}
\mlsysaffiliation{ucla}{University of California, Los Angeles}
\mlsyscorrespondingauthor{Yong Liu}{liuyong@gatech.edu}
\mlsyscorrespondingauthor{Yeonjoon Jung}{yeonjoon.jung@gatech.edu}
\mlsyscorrespondingauthor{Yingyan (Celine) Lin}{ylin715@gatech.edu}
\vskip 0.3in
\begin{abstract}
Standard autoregressive (AR) decoding generates only one token per forward pass, limiting throughput. Diffusion language models can predict multiple tokens in parallel, but many AR-to-diffusion conversion methods rely on costly full fine-tuning. We investigate whether low-rank updates can recover diffusion performance while keeping the AR backbone frozen. We first use truncated singular value decomposition (SVD) to compute low-rank approximations of the weight updates. This approximation preserves most of the benchmark performance of Fast-dLLM v2 and OPDLM but performs poorly on Dream-Base and Efficient-DLM. For the latter two models, we refine the low-rank factors on 0.3B tokens. Both models then approach the performance of their full diffusion checkpoints. These results show that AR-to-diffusion adaptation can be achieved with low-rank updates while keeping the original AR weights frozen.
Motivated by these findings, we present \textbf{TriAD}, a tri-mode language model that supports AR generation, standalone diffusion, and self-speculative decoding on a frozen AR backbone. We train only switchable low-rank adapters and separate normalization parameters. With adaptation disabled, it runs the original AR model. For self-speculative decoding, TriAD uses a shallow diffusion path that reuses the AR model's prefix key-value (KV) cache to draft multiple tokens in parallel. On Qwen3-8B, the drafter retains the final 16 of 36 decoder layers and skips every other FFN while preserving all 16 attention sublayers. The original full-depth AR model verifies the proposed tokens. For standalone diffusion, we extend adaptation to all 36 decoder layers.
In standalone diffusion mode, TriAD outperforms Nemotron-Labs-Diffusion across eight benchmarks on average, achieving a mean score of 70.7 compared with 69.9. Across seven decoding benchmarks on a single H200 at a batch size of one, self-speculative decoding achieves a mean decode-phase speedup of $5.47\times$. Under the same evaluation protocol, TriAD outperforms EAGLE-3 and DFlash in both acceptance length and speedup.

\textbf{Links:}\hspace{2pt}
\href{https://gatech-eic.github.io/TriAD/}{Project} 
$\vert$ \href{https://github.com/GATECH-EIC/TriAD}{Code} (GitHub) $\vert$ \href{https://hf.co/collections/GaTech-EIC/triad}{Models} (Hugging Face) $\vert$ \href{https://hf.co/collections/GaTech-EIC/triad}{Dataset} (Hugging Face)

\end{abstract}

]
\printAffiliationsAndNotice{\mlsysEqualContribution}

\section{Introduction}
\label{sec:introduction}

Standard autoregressive (AR) decoding generates one token per forward pass, limiting throughput at small batch sizes, where inference is often memory-bound. Diffusion language models instead predict tokens at multiple positions in parallel~\citep{lou2024sedd,sahoo2024mdlm,nie2025llada,arriola2025block}. This parallelism can increase arithmetic intensity and improve hardware utilization, enabling two distinct decoding strategies. In standalone diffusion decoding, the model commits multiple tokens directly without AR verification. In speculative decoding, it proposes draft tokens that an AR target model verifies in a single forward pass~\citep{leviathan2023fast}. DFlash, for example, trains a separate block diffusion drafter to accelerate a frozen AR target~\citep{chen2026dflash}.

Recent work has integrated AR and diffusion generation into a shared backbone~\citep{liu2025tidar,fu2026nemotronlabsdiffusiontrimodelanguagemodel}. However, jointly optimizing the backbone for both objectives can alter the original AR behavior and incur substantial training costs. Nemotron-Labs-Diffusion, for example, supports AR generation, standalone diffusion, and self-speculative decoding, in which its diffusion path drafts tokens and its AR path verifies them. To acquire these capabilities, Nemotron updates the shared backbone using 300B tokens during its joint AR and diffusion training stage (Table~\ref{tab:nemotron_draft_efficiency}). These limitations motivate our central question: \emph{Can we efficiently extend a pretrained AR model to support both standalone diffusion and self-speculative decoding while preserving its original parameters and AR behavior?}

\begin{figure}[!t]
    \centering
    \includegraphics[width=\columnwidth]{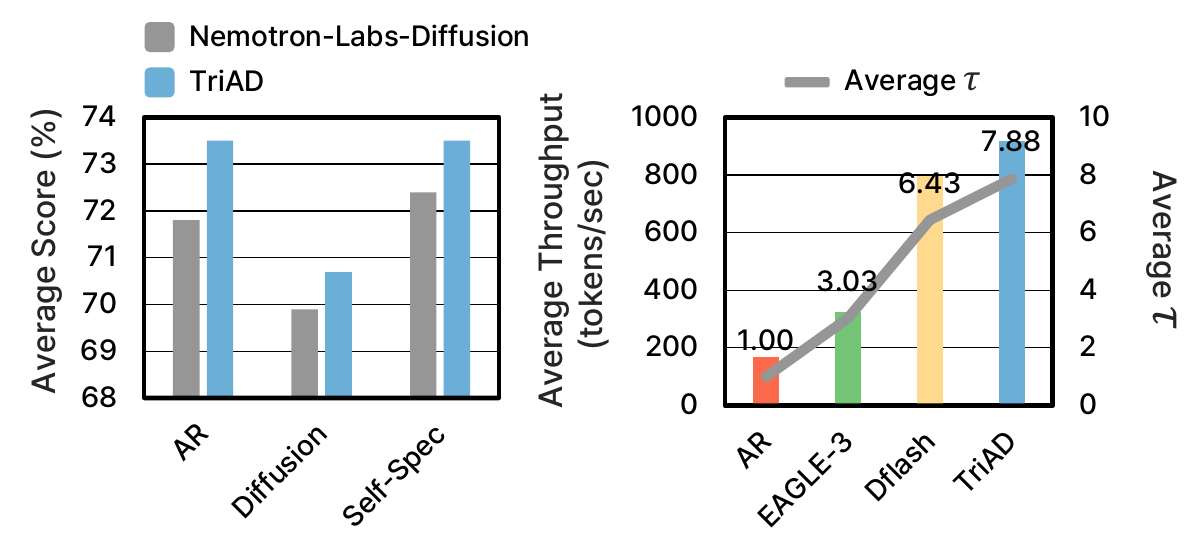}
    \vspace{-1.0cm}
    \caption{TriAD achieves higher average accuracy than Nemotron-Labs-Diffusion across all three decoding modes (left) and higher average throughput and acceptance length $\tau$ than EAGLE-3 and DFlash (right). See Tables~\ref{tab:benchmark_instruct_qwen3} and~\ref{tab:inference_speedup} for details.}
    \label{fig:intro}
\end{figure}

We first investigate whether low-rank updates suffice to adapt pretrained AR models for diffusion generation. By analyzing the weight updates of existing AR-derived diffusion models~\citep{wu2025fastdllmv2,su2026opdlm,ye2025dream,fu2025efficientdlm}, we find that low-rank adaptation can retain or recover most of their diffusion performance (Section~\ref{sec:low_rank}). For Fast-dLLM v2 7B, a training-free rank-128 approximation of the weight updates via singular value decomposition (SVD) retains 94\% of the model's mean benchmark score. For Dream-7B-Base and Efficient-DLM 8B, the same approximation performs poorly. However, refining only the low-rank factors and separate copies of the normalization parameters on 0.3B tokens reduces the performance gaps relative to the corresponding full diffusion models to 0.9--3.1 percentage points across the evaluated tasks. All original AR parameters remain frozen throughout refinement. These results show that poor performance after direct SVD projection does not preclude effective low-rank adaptation.

Motivated by this evidence, we introduce \textbf{\METHOD{}}, which supports all three decoding modes through switchable low-rank adapters~\citep{hu2022lora} on a frozen AR backbone. Starting directly from the pretrained AR checkpoint, we train only the adapters and separate copies of the normalization parameters. Disabling the adapters and restoring the original normalization parameters preserve the original AR behavior without requiring an auxiliary AR training objective. We first train a shallow diffusion path to draft tokens for self-speculative decoding, with the original full-depth AR path serving as the verifier. We then extend adaptation to all decoder layers to enable standalone diffusion generation. Shallow-draft training uses 15.7B tokens (Table~\ref{tab:nemotron_draft_efficiency}).

Low-rank adaptation reduces the number of trainable parameters, but does not reduce the computational cost of full-depth drafting by itself. A full-depth drafter must still execute every decoder layer before each verification pass. To reduce this cost, we shorten the draft path while retaining access to context encoded by the full AR backbone. Each executed draft layer directly reuses the context key-value (KV) cache of its corresponding AR layer (Section~\ref{sec:context_reuse}). Drafting and verification thus share a single persistent KV cache for the context, eliminating the need to build and maintain a separate draft  cache.

We further reduce drafting cost by combining layer skipping with FFN skipping (Section~\ref{sec:shallow_draft}). On Qwen3-8B, we retain the last 16 of the 36 decoder layers and skip the feed-forward network (FFN) in every other retained layer. This design preserves all 16 attention sublayers while executing only eight FFNs per draft pass. The original full-depth AR model verifies the proposed tokens, allowing self-speculative decoding to reproduce the original model's greedy outputs under matched decoding conditions.

On Qwen3-8B, \METHOD{} matches the original AR model's scores on each of eight quality benchmarks in both AR and self-speculative modes (Table~\ref{tab:benchmark_instruct_qwen3}). In standalone diffusion mode, \METHOD{} achieves a mean score of 70.7, within 2.8 percentage points of AR and above the 69.9 mean for Nemotron-Labs-Diffusion-8B, computed from its reported scores on the same eight tasks. Across seven decoding benchmarks on a single NVIDIA H200 GPU at batch size one, self-speculative decoding achieves mean decode-phase speedups of $5.47\times$ at temperature 0 and $4.38\times$ at temperature 1 over AR decoding at the same temperature. It outperforms EAGLE-3~\citep{li2026eagle} and DFlash in both mean acceptance length and mean speedup at both temperatures (Table~\ref{tab:inference_speedup}).

We make three main contributions.
\begin{enumerate}
    \item We provide empirical evidence that low-rank adaptation can retain or recover most of the performance of existing AR-derived diffusion models, including cases where training-free SVD projection performs poorly.
    \item We introduce \METHOD{}, a tri-mode language model that enables AR generation, standalone diffusion, and self-speculative decoding on a single frozen backbone while preserving the original model's parameters and AR behavior.
    \item We develop a shallow draft path that combines layer skipping, FFN skipping, and reuse of full-depth AR context KV, achieving higher mean acceptance length and decode-phase speedup than EAGLE-3 and DFlash in our evaluation.
\end{enumerate}
\section{Preliminaries}
\label{sec:preliminaries}

\subsection{Autoregressive and Diffusion Language Models}
\label{sec:prelim_ar_diffusion}

An autoregressive (AR) language model represents a sequence distribution through next-token conditionals. 
For a sequence $x=(x_1,\ldots,x_T)\in\mathcal{V}^T$ over vocabulary $\mathcal{V}$, an AR model with parameters $\theta_{\mathrm{AR}}$ factorizes the sequence distribution as
\begin{equation}
p_{\theta_{\mathrm{AR}}}(x)
=
\prod_{t=1}^{T}
p_{\theta_{\mathrm{AR}}}
\left(x_t \mid x_{<t}\right).
\label{eq:ar_factorization}
\end{equation}
We omit prompt conditioning for simplicity.
Causal attention prevents each position from attending to future tokens, while key-value (KV) caching reuses previously computed prefix keys and values across decoding steps.

Masked block diffusion language models generate blocks sequentially and predict multiple tokens within each block in parallel~\citep{arriola2025block,wu2025fastdllmv2}.
We partition $x$ into $N$ contiguous fixed-size blocks $x^{(1)},\ldots,x^{(N)}$.
A block diffusion model with parameters $\theta_{\mathrm{diffusion}}$ factorizes the sequence distribution across blocks as
\begin{equation}
p_{\theta_{\mathrm{diffusion}}}(x)
=
\prod_{b=1}^{N}
p_{\theta_{\mathrm{diffusion}}}
\left(
x^{(b)}
\mid
x^{(<b)}
\right),
\label{eq:diffusion_factorization}
\end{equation}
where $x^{(<b)}$ contains all blocks preceding $b$.
Each block conditional is modeled through iterative denoising.
At each step, the model predicts masked tokens using bidirectional attention within the current block, conditioned on the completed prefix blocks. Recent work also explores token editing to improve the speed--quality trade-off~\citep{bie2026llada21speedingtextdiffusion}.

\subsection{Speculative Decoding}
\label{sec:prelim_speculative}

Speculative decoding accelerates AR inference by drafting multiple candidate tokens and verifying them in parallel with the target model~\citep{leviathan2023fast}.
The proposals may be generated autoregressively or in parallel.

For greedy decoding, consider a verified prefix $x_{1:n}$ and a draft of $\gamma$ tokens
$\widetilde{y}_{1:\gamma}
=
(\widetilde{y}_1,\ldots,\widetilde{y}_\gamma)$.
The AR target computes
\begin{equation}
v_i
=
\underset{v\in\mathcal{V}}{\arg\max}\;
p_{\theta_{\mathrm{AR}}}
\left(
v
\mid
x_{1:n},\widetilde{y}_{<i}
\right),
\qquad
i=1,\ldots,\gamma+1,
\label{eq:spec_target_prediction}
\end{equation}
where $\widetilde{y}_{<1}$ is empty and
$\widetilde{y}_{<\gamma+1}=\widetilde{y}_{1:\gamma}$.
The target evaluates $\gamma+1$ conditional distributions in a single causal forward.

The number of accepted draft tokens is the length of the longest prefix that agrees with the target predictions,
\begin{equation}
a
=
\max
\left\{
k\in\{0,\ldots,\gamma\}
\;\middle|\;
\widetilde{y}_i=v_i
\text{ for all } 1\leq i\leq k
\right\}.
\label{eq:spec_acceptance}
\end{equation}
The decoder commits $\widetilde{y}_{1:a}$ and appends $v_{a+1}$, subject to stopping rules. The extra token replaces the first rejected token or extends the sequence when all tokens are accepted.

Without truncation by stopping rules, each round commits $a+1$ tokens. We report acceptance length $\tau$ as the mean number of tokens actually committed per verification round, including the additional target token when emitted.

For stochastic decoding with deterministic draft proposals, we replace argmax in Eq.~\ref{eq:spec_target_prediction} with independent samples from the corresponding target conditionals.
Applying the same prefix matching and commitment rule preserves the target distribution when the target sampling and stopping rules match those of standard AR sampling~\citep{leviathan2023fast}.
We use this setting in our stochastic evaluation.

\subsection{Low-Rank Adaptation and SVD}
\label{sec:prelim_lora}

\paragraph{Low-rank adaptation.}
Low-rank adaptation (LoRA) freezes pretrained weights and learns low-rank updates~\citep{hu2022lora}. For $W^{\mathrm{AR}}\in\mathbb{R}^{d_{\mathrm{out}}\times d_{\mathrm{in}}}$, the adapted weight is
\begin{equation}
W
=
W^{\mathrm{AR}} + BA,
\qquad
B\in\mathbb{R}^{d_{\mathrm{out}}\times r},
\qquad
A\in\mathbb{R}^{r\times d_{\mathrm{in}}},
\label{eq:lora}
\end{equation}
where $r\ll\min(d_{\mathrm{in}},d_{\mathrm{out}})$.
We absorb the conventional LoRA scaling factor into $A$ and $B$ for notational simplicity.
The update $BA$ has rank at most $r$, and its factors introduce
$r(d_{\mathrm{in}}+d_{\mathrm{out}})$ trainable parameters per adapted matrix.

\paragraph{Singular value decomposition.}
Singular value decomposition (SVD) factorizes a matrix as $M=U\Sigma V^\top$.
Retaining the leading $r$ singular components gives 
$P_r(M)=U_r\Sigma_r V_r^\top$. This approximation minimizes $\|M-X\|_F$ over all matrices $X$ with rank at most $r$~\citep{eckart1936approximation}.
This guarantee concerns matrix reconstruction error and does not imply optimal generation quality.

Truncated SVD approximates a weight update, while LoRA optimizes the model's training objective under a rank constraint. Poor generation quality after SVD projection therefore does not by itself imply insufficient low-rank capacity.

\section{Low-Rank Updates Enable AR-to-Diffusion Adaptation}
\label{sec:low_rank}\definecolor{TriADBackground}{HTML}{EFF3FF}
\definecolor{TriADBorder}{HTML}{08519C}

Several existing diffusion language models are obtained by adapting pretrained AR backbones~\citep{ye2025dream,wu2025fastdllmv2,su2026opdlm,fu2025efficientdlm,bie2025llada20scalingdiffusionlanguage,diffusiongemmateam2026technical}. We investigate whether low-rank updates can preserve the diffusion performance of these models. We first approximate the AR-to-diffusion weight updates using truncated SVD and evaluate the reconstructed models without additional training. We then train the low-rank factors using 0.3B tokens to examine whether training can recover the performance lost during projection.

\begin{figure*}[!t]
    \centering
    \includegraphics[width=\linewidth]{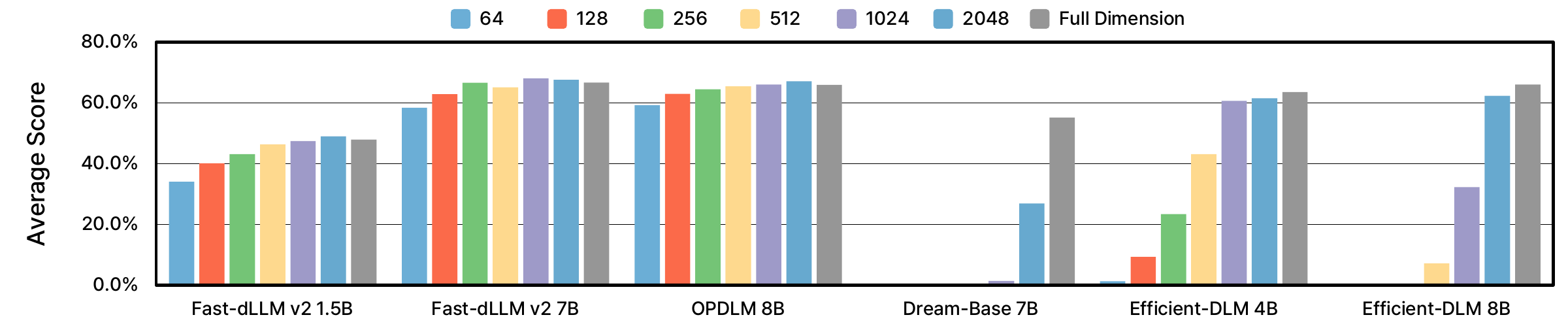}
    \vspace{-0.7cm}
    \caption{Diffusion performance after training-free SVD projection of AR-to-diffusion updates. Bars average HumanEval and MBPP pass@1 and GSM8K and MATH-500 accuracy (\%). Full Dimension denotes the uncompressed diffusion reference. Table~\ref{tab:svd_projection} reports task-level scores.}
    \label{fig:svd_analysis}
\end{figure*}

\paragraph{Training-free SVD projection.}
For each adapted weight matrix, we define the update relative to the original AR checkpoint as
\begin{equation}
\Delta W = W^{\mathrm{diffusion}} - W^{\mathrm{AR}},
\label{eq:weight_delta}
\end{equation}
where $W^{\mathrm{AR}}$ and $W^{\mathrm{diffusion}}$ are the corresponding matrices in the AR and diffusion checkpoints. We reconstruct the weights using a rank-$r$ approximation of this update:
\begin{equation}
\widetilde{W}^{\mathrm{SVD}}_r
=
W^{\mathrm{AR}} + P_r(\Delta W).
\label{eq:svd_projection}
\end{equation}
Evaluating the reconstructed models without further training measures how much diffusion performance the compressed updates retain.

The performance retained after training-free SVD projection varies across checkpoints and ranks (Figure~\ref{fig:svd_analysis} and Table~\ref{tab:svd_projection}). We group the evaluated checkpoints by the AR model they are adapted from and the diffusion model they produce: Fast-dLLM v2 1.5B and 7B and OPDLM 8B adapt instruct AR models into instruct diffusion models (instruct-to-instruct), whereas Dream-7B-Base and Efficient-DLM 4B and 8B adapt base AR models into base diffusion models (base-to-base). At rank 512, the evaluated instruct-to-instruct checkpoints retain most of their full diffusion scores. For example, Fast-dLLM v2 7B achieves an average score of 65.1, approximately 97.5\% of its full diffusion reference score of 66.8. The evaluated base-to-base checkpoints show greater losses at this rank. Efficient-DLM 8B, for example, scores 7.1, approximately 11\% of its full diffusion reference score of 66.0. Higher ranks recover more performance in the base-to-base models, although the extent of recovery varies across checkpoints.

\begin{tcolorbox}[
    colback=TriADBackground,
    colframe=TriADBorder,
    arc=12pt,
    boxrule=1.2pt,
    left=12pt,
    right=12pt,
    top=10pt,
    bottom=10pt,
    before skip=6pt,
    after skip=6pt
]
\textbf{Takeaway 1:} Instruct-to-instruct diffusion updates are well approximated by training-free low-rank projection, whereas base-to-base updates are not.
\end{tcolorbox}

\paragraph{SVD-initialized low-rank refinement.}
We next test whether training the low-rank factors can recover performance when direct SVD projection performs poorly. We focus on Dream-7B-Base and Efficient-DLM 8B, two of the evaluated base-to-base checkpoints.

\begin{figure}[!t]
    \centering
    \includegraphics[width=\columnwidth]{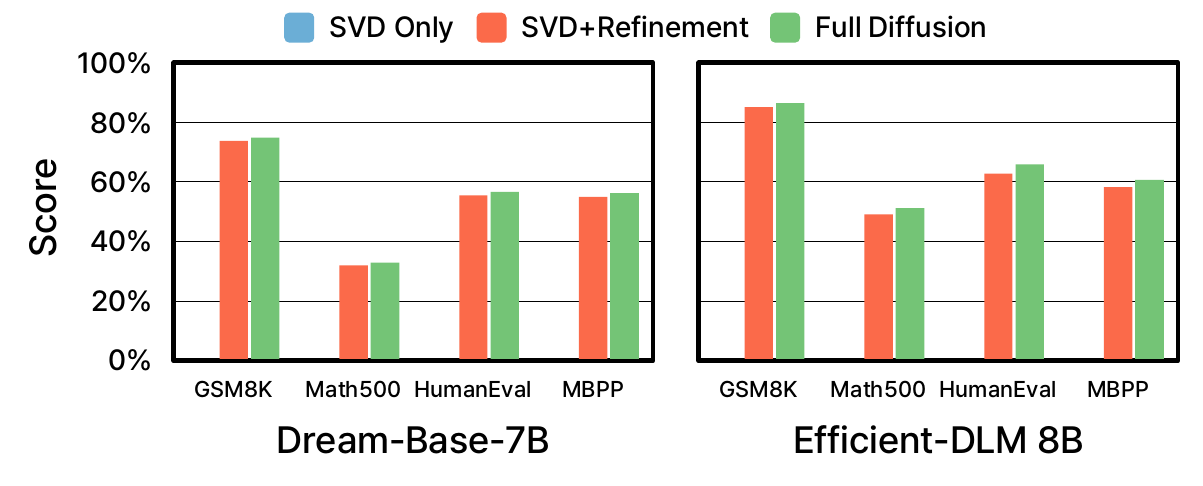}
    \vspace{-1.0cm}
    \caption{Rank-128 SVD projection before and after refining low-rank factors and normalization copies on 0.3B tokens. Full diffusion is the uncompressed reference. We report GSM8K and MATH-500 accuracy and HumanEval and MBPP pass@1, all as percentages. Table~\ref{tab:svd_refinement} gives the scores.}
    \label{fig:svd_refinement}
\end{figure}

We initialize the factors from the truncated SVD approximation and train them together with separate normalization parameter copies using 0.3B tokens spanning code, mathematics, and chat. All original AR parameters remain frozen. Each adapted weight is parameterized as
\begin{equation}
    W_{\phi} = W^{\mathrm{AR}} + BA,\quad B^{(0)}A^{(0)} = P_r(\Delta W),
    \label{eq:lora_parameterization}
\end{equation}
where $\phi$ collects the low-rank factors and trainable normalization copies, and $(0)$ denotes initialization. We apply these updates to the attention and feed-forward projections, token embeddings, and language modeling (LM) head. We optimize only the adaptation parameters under the diffusion objective, keeping the AR backbone frozen:
\begin{equation}
\phi^\star
=
\underset{\phi}{\arg\min}\;
\mathcal{L}_{\mathrm{diffusion}}
\left(
\theta_{\mathrm{AR}},\phi
\right),
\qquad
\theta_{\mathrm{AR}}\ \text{frozen}.
\label{eq:diffusion_adapter_objective}
\end{equation}
The loss is masked-token cross-entropy over complementary masked views. Appendix~\ref{sec:diffusion_training} describes the attention pattern and full objective.

Figure~\ref{fig:svd_refinement} shows that rank-128 refinement brings both checkpoints close to their full diffusion references, with task-level results in Table~\ref{tab:svd_refinement}. On GSM8K, Dream-7B-Base improves from 0.0 to 73.8, compared with 74.8 for its reference. Efficient-DLM 8B improves from 0.7 to 85.1, compared with 86.4 for its reference. The refined models also approach their references on MATH-500, HumanEval, and MBPP. Across the four benchmarks, the remaining gaps are 0.9--1.2 percentage points for Dream-7B-Base and 1.3--3.1 points for Efficient-DLM 8B.

\begin{tcolorbox}[
    colback=TriADBackground,
    colframe=TriADBorder,
    arc=12pt,
    boxrule=1.2pt,
    left=12pt,
    right=12pt,
    top=10pt,
    bottom=10pt,
    before skip=6pt,
    after skip=6pt
]
\textbf{Takeaway 2:} Poor training-free projection does not preclude low-rank adaptation: brief low-rank training nearly recovers full diffusion performance with the AR backbone frozen.
\end{tcolorbox}

\begin{figure*}[!t]
\centering
    \includegraphics[width=\linewidth]{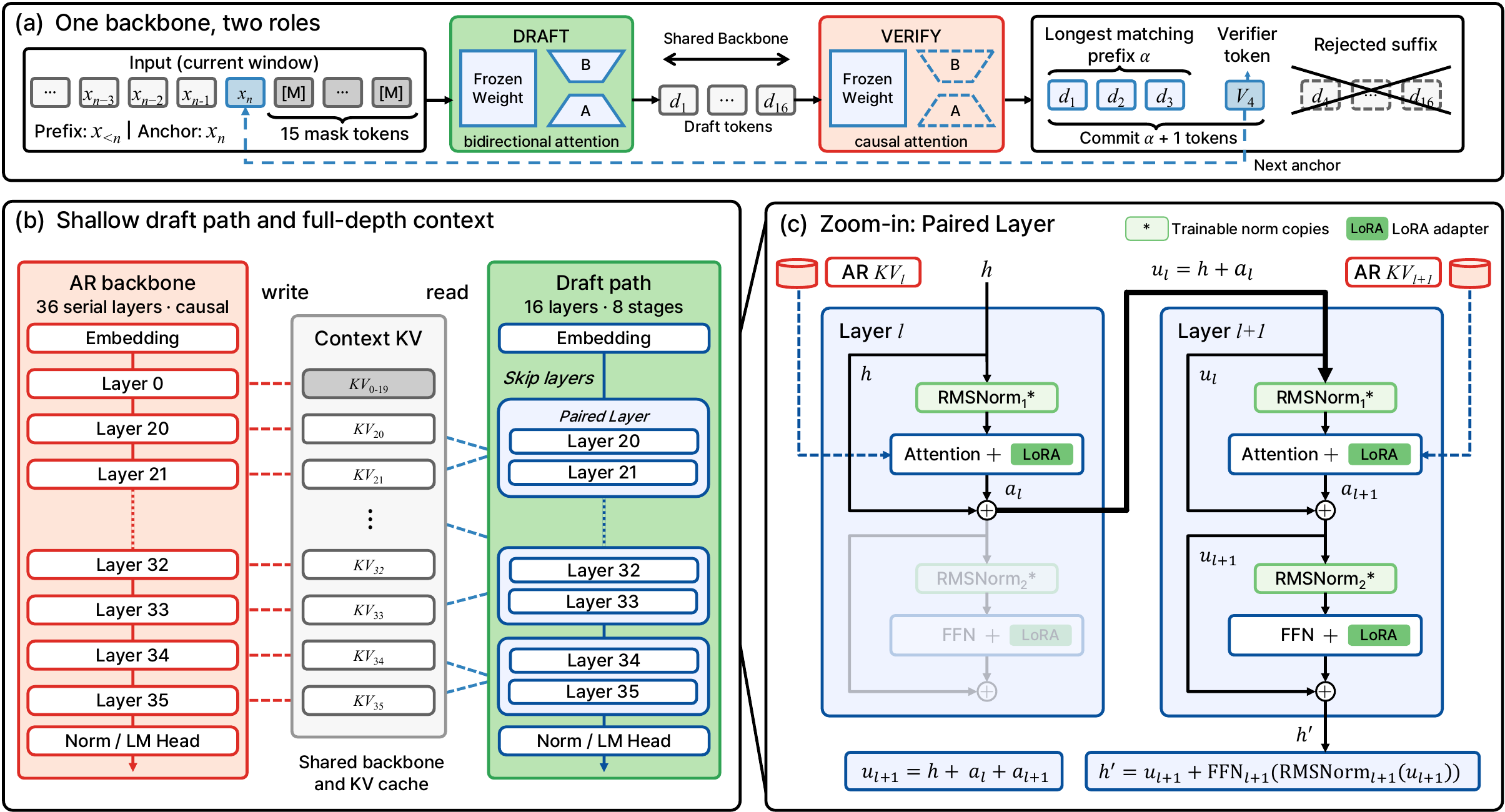}
    \vspace{-0.7cm}
\caption{\METHOD{} self-speculative decoding on Qwen3-8B. (a) Adapted parallel drafting alternates with original AR verification. (b) The 16-layer draft reads the full AR context KV cache. One anchor and 15 masks form its prediction window. (c) Within each layer pair, the draft keeps both attention sublayers, each reading layer-specific AR KV, and skips the FFN of the first layer.}
    \label{fig:triad_overview}
\end{figure*}

\section{TriAD: A Tri-Mode Autoregressive Diffusion Language Model}
\label{sec:tri_mode}

Section~\ref{sec:low_rank} shows that low-rank updates can retain or recover most of the performance of existing AR-derived diffusion models. Motivated by these results, we introduce \METHOD{}, which supports AR generation, standalone diffusion, and self-speculative decoding on one frozen AR backbone. We train a switchable low-rank adapter directly from the original AR checkpoint. To reduce drafting latency, we construct a shallow draft path using layer and FFN skipping. We analyze layer sensitivity and the FFN share of layer weights to characterize this design. The shallow draft reads full-depth AR context KV, and the original backbone verifies its proposals. For standalone generation, we extend adaptation to the remaining 20 layers while keeping the backbone and the previously learned draft parameters fixed.

\subsection{A Tri-Mode Architecture with Switchable Low-Rank Adaptation}
\label{sec:tri_mode_model}

\METHOD{} supports three inference modes on a single frozen backbone, as illustrated in Figure~\ref{fig:triad_overview}. AR generation disables the low-rank adapter to preserve the original model's performance. Standalone diffusion generation (Section~\ref{sec:standalone_extension}) uses an extended diffusion path that adapts all decoder layers. Self-speculative decoding combines a shallow diffusion path for drafting (Section~\ref{sec:shallow_draft}) with the original full-depth AR path for verification.

\paragraph{Switchable adaptation.}
For each adapted weight matrix, a binary gate $g$ controls whether to apply the learned update:
\begin{equation}
W(g)=W^{\mathrm{AR}}+gBA,\qquad g\in\{0,1\},
\label{eq:mode_switch}
\end{equation}
where $BA$ has rank at most $r$, with the fixed LoRA scaling absorbed into the factors. We train $A$ and $B$ together with separate copies of the normalization parameters. Enabling adaptation selects the updated matrices and normalization copies. Disabling it selects the original AR matrices and normalization parameters, which remain frozen throughout training. The inference mode also selects the attention pattern, layer schedule, and active adaptation modules.

\noindent\emph{\textbf{AR mode.}}
With adaptation disabled ($g=0$), \METHOD{} runs the full backbone under causal attention with standard KV caching. This preserves the original AR behavior without an auxiliary AR training loss.

\noindent\emph{\textbf{Diffusion mode.}}
With adaptation enabled ($g=1$), the extended diffusion path iteratively denoises masked tokens using bidirectional attention within the current window. It reads the context KV cache produced by the full AR backbone with adaptation disabled. The decoder commits diffusion predictions without an AR acceptance test, and causal AR passes encode the committed context for subsequent windows. Appendix~\ref{app:evaluation_settings} describes the confidence-based greedy denoising rule and generation settings.

\noindent\emph{\textbf{Self-speculative mode.}}
With adaptation enabled ($g=1$), the shallow diffusion path drafts multiple tokens in one forward pass. For greedy decoding, verification accepts the longest prefix matching the AR model's predictions and appends the next AR-predicted token, subject to EOS and the generation limit. This procedure reproduces the original AR model's output when verification and standard AR decoding use identical target conditionals, tie-breaking, and stopping rules. At $T=1$, the draft remains greedy, while verification compares proposals with tokens sampled from the target distribution. Appendix~\ref{app:evaluation_settings} specifies this stochastic verification procedure.

Low-rank adaptation limits parameter overhead, but a full-depth draft would still require a full backbone pass before verification. We reduce the cost of this pass by shortening the window prediction path while reusing the context KV cache produced by the full AR backbone (Section~\ref{sec:context_reuse}).

\begin{figure}[t]
\centering
    \includegraphics[width=\columnwidth]{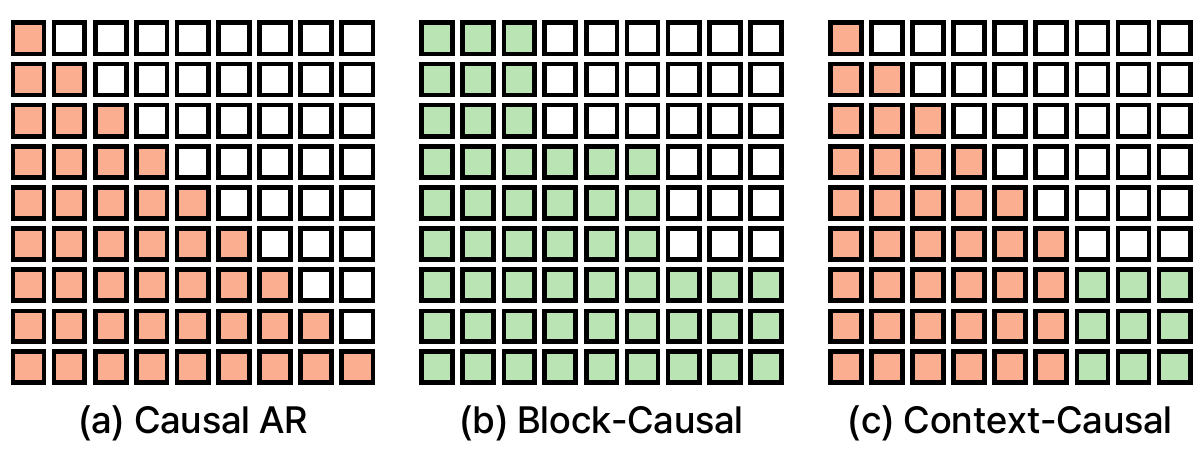}
    \vspace{-1.0cm}
    \caption{Attention patterns. Rows are queries and columns are keys. Colored cells allow attention. (a) Causal AR attention. (b) Bidirectional attention within blocks and causal attention across blocks. (c) A bidirectional prediction window attends to a causally encoded prefix.}
    \label{fig:attention_mask}
\end{figure}

\subsection{Reusing Full-Depth AR Context for Efficient Diffusion Drafting}
\label{sec:context_reuse}
The shallow path shortens window computation while retaining context encoded by AR layers. With adaptation disabled, the AR backbone encodes the prefix under causal attention and produces KV at every layer. Each executed diffusion layer reads the context KV from its corresponding AR layer, regardless of which earlier layers the window skips.

Given a committed prefix $x_{1:n}$, let $\gamma$ denote the number of draft predictions per round. We initialize a window with $\gamma$ input positions as $[x_n,\texttt{[MASK]}^{\times(\gamma-1)}]$, where $x_n$ is the anchor. Our final configuration uses $\gamma=16$, comprising one anchor and 15 masks. Window queries attend to the cached context for $x_{<n}$ and bidirectionally within the window, following the context-causal pattern in Figure~\ref{fig:attention_mask}(c):
\begin{equation}
o^{\ell}=\mathrm{Attn}\!\left(
Q^{\ell}_{\mathrm{win}},
[K^{\ell}_{\mathrm{ctx}};K^{\ell}_{\mathrm{win}}],
[V^{\ell}_{\mathrm{ctx}};V^{\ell}_{\mathrm{win}}]
\right).
\label{eq:context_causal_att}
\end{equation}
Here, $\mathrm{Attn}$ denotes scaled dot-product attention, and $[\,\cdot\,;\,\cdot\,]$ denotes concatenation along the sequence dimension. The adapted layer computes the window queries, keys, and values, while the corresponding AR layer supplies the cached context keys and values. Excluding $x_n$ from the context read avoids duplicating the anchor.

The prediction path only reads the persistent AR cache, and its window KV remains temporary. In self-speculative decoding, we retain AR KV for the accepted prefix and discard states for rejected proposals. The additional AR-predicted token becomes the next anchor and remains uncached. Standalone diffusion instead uses causal AR passes to encode committed context, again leaving the next anchor uncached. Both modes maintain a single persistent context cache.

\definecolor{TriADBackground}{HTML}{EFF3FF}

\begin{figure}[!t]
\centering
    \includegraphics[width=\columnwidth]{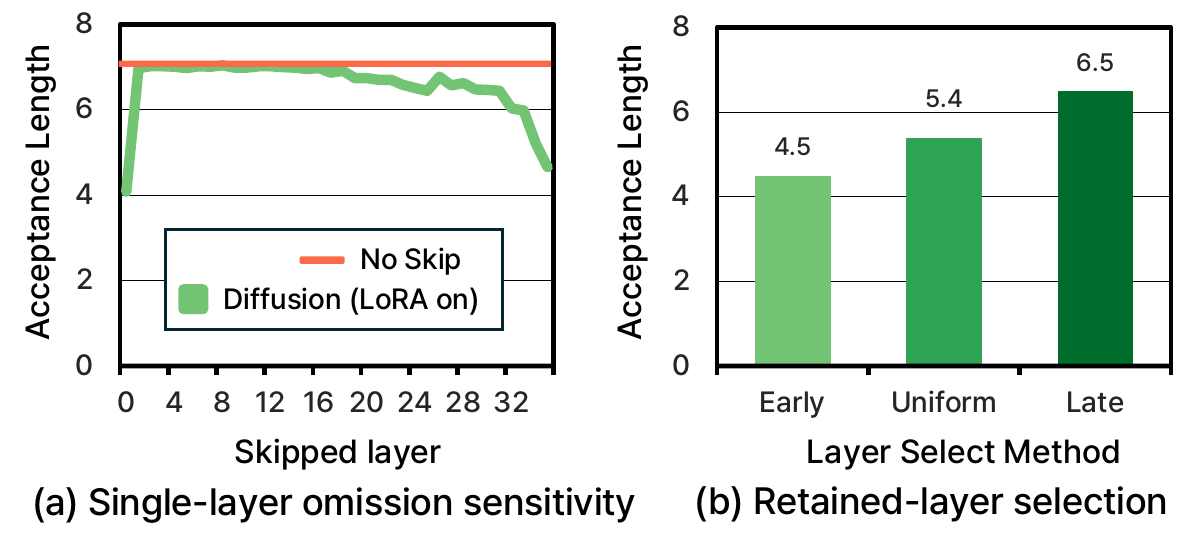}
    \vspace{-0.7cm}
    \caption{Qwen3-8B layer diagnostics on GSM8K. (a) Single-layer omission from a fixed full-depth draft without retraining. (b) Early, uniform, and late 18-layer serial paths trained separately under matched budgets. Layer indices are zero-based. Acceptance length includes the additional AR token.}
    \label{fig:layer_analysis}
\end{figure}

\subsection{Shallow Drafting through Layer and FFN Skipping}
\label{sec:shallow_draft}
We optimize the draft path through two complementary strategies: \textbf{layer skipping} reduces the number of executed layers, while \textbf{FFN skipping} reduces weight accesses within the retained layers. We first select the layers to retain, then skip the FFN in every other retained layer.

\noindent\emph{\textbf{Layer skipping.}}
Prior work accelerates self-speculation through layer skipping or early exit~\citep{zhang2024draftverify,elhoushi2024layerskip}, while layer pruning exploits redundancy for compression~\citep{men2025shortgpt}.
We probe layer sensitivity on GSM8K using a full-depth \METHOD{} variant whose diffusion adapter is trained on all 36 Qwen3-8B decoder layers in sequence. During drafting, we skip one layer at a time without retraining while the full AR backbone supplies context KV. Figure~\ref{fig:layer_analysis}(a) shows that omitting one of the final layers reduces average acceptance length more than omitting most early intermediate layers. This pattern is consistent with concentrating window computation in deeper layers.

We further compare layer placement by training separate adapters for early, uniformly spaced, and late 18-layer serial paths for the same number of training steps (Figure~\ref{fig:layer_analysis}(b)). The late-layer path commits 6.5 tokens per round, compared with 4.5 for the early selection, 5.4 for the uniformly spaced selection, and 7.0 for the full-depth draft. It thus commits about 93\% as many tokens per round as the full-depth draft while executing half as many decoder layers. These comparisons consider 18-layer serial paths. Consistent with these observations, our draft path skips the early layers and retains a contiguous block of final layers.

\noindent\emph{\textbf{FFN skipping.}}
In \METHOD{}, retaining more draft layers allows the draft to reuse context KV from more layers of the AR backbone (Section~\ref{sec:context_reuse}). Access to these additional contextual representations may improve the acceptance length $\tau$. However, the additional drafting latency can offset this gain. For example, in the DFlash depth ablation, increasing the number of draft layers from five to eight improves $\tau$ on all three benchmarks but lowers the average speedup~\citep[Table~6]{chen2026dflash}.

The attention and FFN sublayers contribute differently to this trade-off. Only attention reads the context KV of the corresponding AR layer, while the FFN accounts for 78.3\% of the combined attention and FFN projection weights in each Qwen3-8B decoder layer~\citep{yang2025qwen3}. At small batch sizes, each draft forward pass applies these weights to only $\gamma$ window positions per sequence, limiting weight reuse across positions. Sublayer pruning for model compression finds many attention sublayers redundant and often removes them before FFNs~\citep{he2024matters,zhang2024finercut}. In contrast, to reduce weight accesses while preserving all context reads, we keep all attention sublayers and skip the FFN in every other retained layer. FFN-SkipLLM similarly skips FFN blocks during AR decoding, keeping the KV cache complete~\citep{jaiswal2024ffnskipllm}. It selects the skipped blocks adaptively for each input, whereas \METHOD{} uses a fixed pattern and trains the draft adapter under it.

Specifically, let $a_{\ell}(h)$ denote the attention update of layer $\ell$, including its input normalization and output projection. We partition the retained layers into consecutive layer pairs $(\ell,\ell+1)$ and execute them in their original order. Within each pair, layer $\ell$ is attention-only, while layer $\ell+1$ keeps both sublayers. Each attention sublayer reads the context KV of its corresponding AR layer. The pair thus computes
{%
  \setlength{\abovedisplayskip}{15pt}%
  \setlength{\belowdisplayskip}{15pt}%
  \setlength{\abovedisplayshortskip}{0pt}%
  \setlength{\belowdisplayshortskip}{0pt}%
  \begin{equation}
  \begin{gathered}
  u_{\ell} = h+a_{\ell}(h),\quad u_{\ell+1} = u_{\ell}+a_{\ell+1}(u_{\ell}),\\
  h' = u_{\ell+1}+\mathrm{FFN}_{\ell+1}\bigl(\mathrm{RMSNorm}_{\ell+1}(u_{\ell+1})\bigr).
  \end{gathered}
  \label{eq:single_ffn_pair}
  \end{equation}%
}
Here, $u_{\ell+1}$ combines the attention updates of both layers and serves as the input to the FFN of layer $\ell+1$, and $\mathrm{RMSNorm}_{\ell+1}$ is a trainable copy of the normalization preceding this FFN. This computation differs from the original network, where layer $\ell+1$ also receives the FFN update of layer $\ell$. We train the adapter with this modified computation. We keep the second FFN so that, as in the original network, the pair output is produced by the FFN of layer $\ell+1$ before entering the next pair.

\noindent\emph{\textbf{Final configuration.}}
We pair the last 16 layers of Qwen3-8B in order, starting with $(20,21)$ and ending with $(34,35)$. The draft executes 16 attention and eight FFN sublayers, skipping the FFNs of layers $20,22,\ldots,34$. Relative to an eight-layer full draft, \METHOD{} executes the same number of FFNs but reads context KV from twice as many AR layers. Compared with eight pairs of full decoder layers, it accesses 39.1\% fewer attention and FFN projection weights while retaining all 16 attention sublayers.

\subsection{Training the Shallow Diffusion Path}
\label{sec:shallow_training}
We train the shallow draft path to accommodate the hidden states introduced by layer and FFN skipping. Starting directly from the original AR checkpoint, we train a fresh LoRA adapter on the executed attention and FFN projections, token embeddings, and LM head, together with separate normalization copies. The original backbone weights and normalization parameters remain frozen. Training has two stages: we first minimize a cross-entropy loss and then continue with on-policy distillation from the AR model.

\noindent\emph{\textbf{Anchor-window construction.}}
We use anchor-based prediction windows~\citep{chen2026dflash}. A full-depth AR forward pass computes causal context KV with adaptation disabled and no gradients. For each uniformly sampled anchor $a$, we construct $[x_a,\texttt{[MASK]}^{\times(\gamma-1)}]$. Each window attends bidirectionally within itself and reads only AR KV for $x_{<a}$, with no access to other training windows. With zero-based window indexing, the logits at position $k-1$ predict $x_{a+k}$ for $k=1,\ldots,\gamma$. Thus, the anchor and $\gamma-1$ masks produce $\gamma$ next-token predictions.

\noindent\emph{\textbf{Stage 1: cross-entropy.}}
We supervise these predictions with response tokens generated by the original AR model. Let $\mathcal{I}$ be the set of valid supervised anchor--offset pairs $(a,k)$ in a micro-batch, excluding prompt and padding targets. We minimize
\begin{equation}
\mathcal{L}_{\mathrm{block}}
 = -\frac{1}{|\mathcal{I}|}
 \sum_{(a,k)\in\mathcal{I}}
 \log p_{\phi}(x_{a+k}\mid x_{\le a}).
\label{eq:anchor_training}
\end{equation}

\noindent\emph{\textbf{Stage 2: on-policy distillation.}}
Stage~1 trains on teacher-forced continuations, while at inference later draft positions are verified after the draft's own earlier proposals. Following Nemotron-Labs-Diffusion~\citep{fu2026nemotronlabsdiffusiontrimodelanguagemodel}, we continue training with targets from the frozen AR verifier on the draft's own outputs. For each window, the draft proposes $\widetilde{y}_{1:\gamma}$, sampled at temperature 1 with probability 0.9 and taken greedily otherwise. The AR verifier, with adaptation disabled, scores these proposals over the same context cache, so its logits $t_k$ condition on $x_{\le a}$ and $\widetilde{y}_{<k}$, as in verification. Let $y_k=\arg\max t_k$, and let $m$ be the length of the longest prefix with $\widetilde{y}_k=y_k$. We supervise only offsets $k\le\min(m+1,\gamma)$, since logits at later offsets condition on continuations that verification never reaches. On the union $S$ of the top-200 entries of the verifier and draft logits $t_k$ and $s_k$, let $p=\mathrm{softmax}(t_{k,S}/T_{\mathrm{KD}})$ and $q=\mathrm{softmax}(s_{k,S}/T_{\mathrm{KD}})$ with $T_{\mathrm{KD}}=3$. The per-position loss terms are
\begin{equation}
\begin{aligned}
\ell^{\mathrm{KD}}_k &= \beta\,\mathrm{KL}(p\,\|\,q)+(1-\beta)\,\mathrm{TV}(p,q),\\
\ell^{\mathrm{CE}}_k &= -\log\mathrm{softmax}(s_{k,S})_{y_k},
\end{aligned}
\label{eq:nld_loss}
\end{equation}
where $\mathrm{TV}$ is the total-variation distance, $\mathrm{sg}(\cdot)$ denotes stop-gradient, $\beta=\mathrm{sg}\bigl(\exp(-\eta\sum_{v\in S}\min(p_v,q_v))\bigr)$, and $\eta=0.5$. We average $\ell^{\mathrm{KD}}_k+\ell^{\mathrm{CE}}_k$ over supervised offsets within each window and then over windows.

On Qwen3-8B, Stage~1 runs for 20,000 steps and Stage~2 for 10,000 steps. Section~\ref{sec:exp_setup} and Appendix~\ref{app:setup} provide the data and schedules of both stages.

\subsection{Extending Adaptation for Standalone Diffusion}
\label{sec:standalone_extension}
We extend diffusion adaptation to all decoder layers, with one adapter per layer. We freeze the original AR backbone and the adapters and normalization copies learned for the 16-layer shallow draft. We then train LoRA modules and normalization copies in the remaining 20 layers. Standalone diffusion enables all 36 layer adapters and their normalization copies. It executes layers 0--19 in full and retains the eight learned layer pairs with the same FFN skipping, evaluating 36 attention and 28 FFN sublayers. Self-speculative drafting enables only the adapters and normalization copies in the original retained layers and uses the 16-layer path.

\section{Experiments}
\label{sec:experiments}

We evaluate the generation quality of \METHOD{} across the three inference modes and measure self-speculative decoding efficiency at a batch size of 1. We also compare trainable parameter counts and training schedules, and examine how draft-path design affects acceptance length and decoding cost.

\subsection{Experimental Setup}
\label{sec:exp_setup}

\paragraph{Models and adaptation.}
We build \METHOD{} on the frozen Qwen3-8B backbone~\citep{yang2025qwen3}. Self-speculative drafting executes the last 16 decoder layers with FFN skipping (Section~\ref{sec:shallow_draft}), while AR generation and verification use all 36 layers. The shallow draft uses a rank-256 adapter and separate copies of the normalization parameters. We initialize this path directly from the original AR checkpoint and train only the LoRA matrices and normalization copies. Standalone diffusion reuses these fixed adaptation parameters and additionally trains LoRA modules and normalization copies in the 20 previously skipped layers (Section~\ref{sec:standalone_extension}). 

Tables~\ref{tab:benchmark_instruct_qwen3} and~\ref{tab:inference_speedup} use the final \METHOD{} checkpoints. Figure~\ref{fig:rejected_position} also uses the final checkpoints, and all of its draft paths use the same training settings. Some of the remaining analyses use intermediate checkpoints, so their acceptance lengths need not match those of the final checkpoints.

\paragraph{Training data and optimization.}
For shallow draft training, we combine the prompt sources of DFlash~\citep{chen2026dflash} and DSpark~\citep{cheng2026dspark}: prompts from the Nemotron Post-Training Dataset V2~\citep{nathawani2025nemotronv2} and Evol-CodeAlpaca~\citep{luo2024wizardcoder}, the math, code, chat, and instruction-following subsets of Open-PerfectBlend~\citep{xu2024perfectblend}, and code prompts from OpenCodeInstruct~\citep{ahmad2025opencodeinstruct}. Prompts that overlap with the evaluation benchmarks are removed by $n$-gram decontamination. Since the draft is trained to predict the target model's own continuations, every response is generated by
Qwen3-8B in non-thinking mode. The resulting 1.72M conversations are rendered with the Qwen3 chat template,
padded with the mask token, and packed into
sequences of 2,048 tokens. Only response tokens contribute to the training loss. We train the shallow draft path for 20,000 steps with the objective in Eq.~\ref{eq:anchor_training} and then for 10,000 steps with on-policy distillation (Eq.~\ref{eq:nld_loss}). The mask
token reuses an unused vocabulary ID, so the embedding matrix is not expanded.

\begin{table*}[!t]
\centering
\caption{Generation quality (\%) across eight benchmarks. Average is the unweighted mean of the displayed tasks. Nemotron Self-Spec uses quadratic self-speculation. SDAR settings 1 and 2 correspond to reported TPF values of 1.00 and 1.75.}
\label{tab:benchmark_instruct_qwen3}
\resizebox{\textwidth}{!}{
\begin{tabular}{cccccccc>{\columncolor{TriADBackground}}c>{\columncolor{TriADBackground}}c>{\columncolor{TriADBackground}}c}
\toprule
\textbf{Model}
& \begin{tabular}[c]{@{}c@{}}\textbf{Qwen3}\\ \textbf{8B}\end{tabular}
& \begin{tabular}[c]{@{}c@{}}\textbf{Dream-7B}\\ \textbf{Instruct}\end{tabular}
& \multicolumn{2}{c}{\begin{tabular}[c]{@{}c@{}}\textbf{SDAR-8B}\\ \textbf{Chat}\end{tabular}}
& \multicolumn{3}{c}{\begin{tabular}[c]{@{}c@{}}
\textbf{Nemotron-Labs-} \\
\textbf{Diffusion-8B}
\end{tabular}}
& \multicolumn{3}{>{\columncolor{TriADBackground}}c}{
\begin{tabular}[c]{@{}c@{}}
\textbf{\METHOD{}-8B}\\
\textbf{(Tri-Mode in One Model)}
\end{tabular}} \\
\midrule
Gen. Mode
& AR & Diff. & Diff.\textsuperscript{1} & Diff.\textsuperscript{2} & AR & Diff. & Self-Spec & AR & Diff. & Self-Spec \\
\midrule

\multicolumn{11}{c}{\textit{Knowledge and Scientific Reasoning}} \\ \midrule
MMLU 
& 79.5 & 67.0 & 78.6 & 78.8 & 79.9 & 78.7 & 80.0 & 79.5 & 77.3 & 79.5 \\
GPQA 
& 53.0 & 33.0 & 40.2 & 30.8 & 44.4 & 43.9 & 44.3 & 53.0 & 51.0 & 53.0  \\
\midrule
\multicolumn{11}{c}{\textit{Instruction Following}} \\ \midrule
IFEval
& 87.3 & 62.5 & 61.4 & 60.1 & 68.7 & 68.3 & 71.0 & 87.3 & 79.3 & 87.3   \\

\midrule
\multicolumn{11}{c}{\textit{Coding}} \\ \midrule
HumanEval
& 82.3 & 55.5 & 78.7 & 79.3 & 80.5 & 78.7 & 79.3 & 82.3 & 78.1 & 82.3  \\
MBPP
& 81.5 & 58.8 & 72.0 & 67.3 & 85.2 & 83.9 & 85.2 & 81.5 & 78.6 & 81.5   \\

\midrule
\multicolumn{11}{c}{\textit{Mathematical Reasoning}} \\ \midrule
MATH-500
& 84.2 & 43.0 & 78.6 & 72.4 & 88.0 & 85.8 & 88.8 & 84.2 & 81.2 & 84.2    \\
GSM8K
& 93.3 & 81.0 & 91.3 & 88.5 & 94.0 & 93.0 & 94.2 & 93.3 & 93.0 & 93.3  \\
AIME25 
& 26.7 & 3.3 & 10.0 & 3.3 & 33.3 & 26.7 & 36.7 & 26.7 & 26.7 & 26.7 \\

\midrule\textbf{Average} & 73.5 & 50.5 & 63.9 & 60.1 & 71.8 & 69.9 & 72.4 & 73.5 & 70.7 & 73.5 \\
\bottomrule
\end{tabular}
}
\end{table*}

\paragraph{Benchmarks and baselines.}
We evaluate generation quality on knowledge and scientific reasoning (MMLU and GPQA), instruction following (IFEval~\citep{zhou2023ifeval}), code generation (HumanEval~\citep{chen2021humaneval} and MBPP~\citep{austin2021mbpp}), and mathematical reasoning (MATH-500~\citep{hendrycks2021math,lightman2023verify}, GSM8K~\citep{cobbe2021gsm8k}, and AIME 2025). Table~\ref{tab:benchmark_instruct_qwen3} compares the three modes of \METHOD{} with Qwen3-8B, Nemotron-Labs-Diffusion-8B~\citep{fu2026nemotronlabsdiffusiontrimodelanguagemodel}, Dream-7B-Instruct~\citep{ye2025dream}, and SDAR-8B-Chat~\citep{cheng2025sdar}. We measure the Qwen3-8B and \METHOD{} columns ourselves and quote all other baseline task scores from Table 5 of Nemotron-Labs-Diffusion-8B~\citep{fu2026nemotronlabsdiffusiontrimodelanguagemodel}. For our local evaluation, we follow its benchmark evaluation protocols, disable thinking, and use greedy decoding ($T=0$).

For decoding efficiency, we compare against AR decoding, EAGLE-3, and DFlash~\citep{chen2026dflash} on Qwen3-8B across GSM8K, MATH-500, AIME 2025, HumanEval, sanitized MBPP, LiveCodeBench release\_v6 (LCB), and MT-Bench. The EAGLE-3 and DFlash results in Table~\ref{tab:inference_speedup} are measured in our evaluation environment.

\paragraph{Decoding-efficiency evaluation.}
We report decode-phase speedup over AR decoding at the same temperature and average acceptance length $\tau$, the mean number of tokens committed per verification round, including the additional AR token. For each temperature setting, AR, EAGLE-3, DFlash, and \METHOD{} use the same Qwen3-8B target, prompts, and generation limits on a single NVIDIA H200 GPU with batch size 1 and BF16 precision. We evaluate greedy decoding at $T=0$ and stochastic sampling at $T=1$, with $\mathrm{top\_p}=1$ and no top-$k$ truncation ($\mathrm{top\_k}=0$). These sampling parameters match the unrestricted target sampling in the released DFlash implementation~\citep{chen2026dflash}. For stochastic \METHOD{} decoding, we retain greedy draft proposals and verify them by matching against target samples (Appendix~\ref{app:evaluation_settings}). All methods use a common PyTorch framework with matched compilation and CUDA graph execution policies. We additionally apply kernels tailored to \METHOD{}'s KV sharing structure. Timing excludes prefill, compilation, graph capture, and warmup. Acceptance length and speedup are measured under the same final execution configuration. Appendix~\ref{app:evaluation_settings} details the execution and timing protocol.

\begin{table*}[!t]
    \centering
    \caption{Qwen3-8B decode-phase speedup over AR and acceptance length $\tau$ at $T=0$ and $T=1$. Each speedup uses the same-temperature AR baseline. $\tau$ counts committed tokens per verification round, including the additional AR token. Averages are unweighted seven-task means. Bold marks the best result within each temperature.}
    \label{tab:inference_speedup}
    \resizebox{\textwidth}{!}{
    \begin{tabular}{l*{8}{cc}}
    \toprule
    \multirow{3}{*}{\textbf{Method}} &
    \multicolumn{6}{c}{\textsc{Math}} &
    \multicolumn{6}{c}{\textsc{Code}} &
    \multicolumn{2}{c}{\textsc{Chat}} &
    \multicolumn{2}{c}{\textsc{Avg.}} \\
    \cmidrule(lr){2-7}
    \cmidrule(lr){8-13}
    \cmidrule(lr){14-15}
    \cmidrule(lr){16-17}
    &
    \multicolumn{2}{c}{GSM8K} &
    \multicolumn{2}{c}{MATH-500} &
    \multicolumn{2}{c}{AIME 2025} &
    \multicolumn{2}{c}{HumanEval} &
    \multicolumn{2}{c}{MBPP} &
    \multicolumn{2}{c}{LCB} &
    \multicolumn{2}{c}{MT-Bench} &
    \multicolumn{2}{c}{} \\
    \cmidrule(lr){2-17}
    &
    Speedup & $\tau$ &
    Speedup & $\tau$ &
    Speedup & $\tau$ &
    Speedup & $\tau$ &
    Speedup & $\tau$ &
    Speedup & $\tau$ &
    Speedup & $\tau$ &
    Speedup & $\tau$ \\
    \midrule
    \multicolumn{17}{l}{\textbf{Temperature $T=0$ (greedy decoding)}} \\
    \midrule
    EAGLE-3
    & $2.21\times$ & 3.26
    & $1.98\times$ & 3.11
    & $2.00\times$ & 3.10
    & $2.16\times$ & 3.23
    & $1.85\times$ & 2.88
    & $1.68\times$ & 2.75
    & $1.69\times$ & 2.86
    & $1.94\times$ & 3.03 \\
    DFlash
    & $5.11\times$ & 6.41
    & $5.85\times$ & 7.98
    & $5.32\times$ & 7.04
    & $5.16\times$ & 6.51
    & $4.44\times$ & 5.90
    & $4.92\times$ & 6.99
    & $2.45\times$ & 4.21
    & $4.75\times$ & 6.43 \\
    TriAD
    & $\boldsymbol{6.89\times}$ & \textbf{9.51}
    & $\boldsymbol{6.64\times}$ & \textbf{9.45}
    & $\boldsymbol{5.38\times}$ & \textbf{8.23}
    & $\boldsymbol{5.66\times}$ & \textbf{7.59}
    & $\boldsymbol{5.18\times}$ & \textbf{6.80}
    & $\boldsymbol{5.73\times}$ & \textbf{8.44}
    & $\boldsymbol{2.82\times}$ & \textbf{5.14}
    & $\boldsymbol{5.47\times}$ & \textbf{7.88} \\

    \midrule
    \multicolumn{17}{l}{\textbf{Temperature $T=1$ (stochastic sampling)}} \\
    \midrule
    EAGLE-3 
    & $1.99\times$ & 3.17 
    & $1.81\times$ & 2.91 
    & $1.63\times$ & 2.72 
    & $1.93\times$ & 3.09 
    & $1.78\times$ & 2.82 
    & $1.60\times$ & 2.62 
    & $1.63\times$ & 2.72 
    & $1.77\times$ & 2.86 \\
    DFlash 
    & $4.46\times$ & 6.00 
    & $4.44\times$ & 6.43 
    & $3.14\times$ & 4.72 
    & $4.01\times$ & 5.51 
    & $3.68\times$ & 5.07 
    & $4.42\times$ & 6.67 
    & $2.26\times$ & 3.79 
    & $3.77\times$ & 5.46 \\
    \METHOD{}
    & $\boldsymbol{5.79\times}$ & \textbf{8.12} 
    & $\boldsymbol{4.95\times}$ & \textbf{7.44} 
    & $\boldsymbol{3.34\times}$ & \textbf{5.31} 
    & $\boldsymbol{4.24\times}$ & \textbf{6.06} 
    & $\boldsymbol{4.47\times}$ & \textbf{5.90} 
    & $\boldsymbol{5.35\times}$ & \textbf{7.92} 
    & $\boldsymbol{2.51\times}$ & \textbf{4.41} 
    & $\boldsymbol{4.38\times}$ & \textbf{6.45} \\

    \bottomrule
    \end{tabular}
    }
\end{table*}

\subsection{Generation Quality across Three Modes}
\label{sec:exp_diffusion}

Table~\ref{tab:benchmark_instruct_qwen3} compares generation quality across the three decoding modes of \METHOD{} and the AR and diffusion baselines. AR generation and verification use the original backbone.

\paragraph{Standalone diffusion.}
Using the extended adaptation described in Section~\ref{sec:standalone_extension}, \METHOD{} achieves an average benchmark score of 70.7 across the eight tasks, compared with 73.5 for the original AR backbone, a gap of 2.8 percentage points. The Nemotron-Labs-Diffusion-8B task scores in Table~\ref{tab:benchmark_instruct_qwen3} yield an eight-task mean of 69.9. We compute this mean over the displayed tasks, rather than use the source paper's ten-task average.

The gap to AR generation varies across benchmarks. On GSM8K, standalone diffusion scores 93.0, close to the AR score of 93.3. Larger gaps remain on IFEval (79.3 vs.\ 87.3) and HumanEval (78.1 vs.\ 82.3).

\paragraph{AR and self-speculative decoding.}
The AR and self-speculative modes of \METHOD{} match the original Qwen3-8B scores reported in Table~\ref{tab:benchmark_instruct_qwen3} on all eight benchmarks, with an average score of 73.5 in both modes. Self-speculative decoding uses the shallow diffusion path for drafting and the original AR backbone for verification. Under identical decoding conditions, self-speculative decoding preserves the original AR model's greedy outputs.

\subsection{Self-Speculative Decoding Efficiency}
\label{sec:exp_spec}

\paragraph{Greedy decoding ($T=0$).}
Across seven benchmarks, \METHOD{} achieves a mean speedup of $5.47\times$ and a mean acceptance length of 7.88 (Table~\ref{tab:inference_speedup}). EAGLE-3 and DFlash achieve $1.94\times$ and $4.75\times$ speedups, with acceptance lengths of 3.03 and 6.43, respectively. \METHOD{} exceeds DFlash in both acceptance length and speedup on all seven tasks. Its speedup ranges from $2.82\times$ on MT-Bench to $6.89\times$ on GSM8K.

\paragraph{Stochastic sampling ($T=1$).}
\METHOD{} achieves a mean speedup of $4.38\times$ and a mean acceptance length of 6.45, compared with $3.77\times$ and 5.46 for DFlash and $1.77\times$ and 2.86 for EAGLE-3. It outperforms both baselines in both metrics on all seven benchmarks, with speedups ranging from $2.51\times$ on MT-Bench to $5.79\times$ on GSM8K. All three methods have lower mean acceptance lengths and speedups than at $T=0$, while \METHOD{} retains its advantage on both metrics.

\subsection{Training and Drafting Efficiency}
\label{sec:exp_cost}

We compare the trainable parameter counts, training schedules, and resulting acceptance lengths of \METHOD{} and DFlash. We also compare AR-to-diffusion adaptation budgets and draft latency with Nemotron-Labs-Diffusion-8B.

\paragraph{Parameter cost.}
We compare the number of trainable parameters, excluding the frozen target model. \METHOD{} trains LoRA matrices and separate normalization copies, while DFlash trains a separate drafter. The final 16-layer \METHOD{} configuration uses 289.7M trainable parameters. The official DFlash drafter for Qwen3-8B has 1.05B trainable parameters, excluding its frozen shared embedding and LM head.

\paragraph{Training budget.}
We train the shallow draft path on 15.7B tokens (10.5B in Stage~1 and 5.2B in Stage~2) from our own training corpus, while the official DFlash checkpoint was trained for six epochs on its original corpus~\citep{chen2026dflash}. At $T=0$, the corresponding average acceptance lengths in Table~\ref{tab:inference_speedup} are 7.88 and 6.43, respectively. \METHOD{} reuses pretrained AR decoder weights and trains only LoRA matrices and separate copies of the normalization parameters for diffusion drafting. These pretrained transformations may reduce the training needed to adapt the shortened path.

\paragraph{Comparison with Nemotron-Labs-Diffusion.}
Table~\ref{tab:nemotron_draft_efficiency} compares the AR-to-diffusion adaptation budgets and GSM8K drafting results of \METHOD{} and Nemotron-Labs-Diffusion-8B~\citep{fu2026nemotronlabsdiffusiontrimodelanguagemodel}. \METHOD{} uses 15.7B adaptation tokens for shallow-draft training, compared with 300B tokens in Nemotron's joint AR--diffusion training stage, excluding its preceding AR-only training and subsequent SFT. We time only the draft forward pass with CUDA graphs on a single H200 GPU at batch size 1 and BF16 precision. The latencies are 1.82\,ms for \METHOD{} and 5.97\,ms for Nemotron. Nemotron reports $\tau=5.89$ on GSM8K for linear self-speculation with LoRA, which already counts the additional verifier token, compared with $\tau=9.51$ for \METHOD{} at $T=0$ in Table~\ref{tab:inference_speedup}.

\begin{table}[t]
\centering
\small
\setlength{\tabcolsep}{4pt}
\caption{Adaptation budgets, draft-forward latency, and acceptance length on GSM8K. $\tau$ counts committed tokens per verification round, including the additional verifier token.}
\label{tab:nemotron_draft_efficiency}
\begin{tabular}{lccc}
\toprule
\textbf{Method} & \shortstack{\textbf{Training} \textbf{tokens}} & \shortstack{$\boldsymbol{T_{\mathrm{draft}}}$\textbf{(ms)}} & $\boldsymbol{\tau}$ \\
\midrule
\shortstack[l]{Nemotron-Labs-\\Diffusion-8B} & 300B & 5.97 & 5.89 \\
\METHOD{} & 15.7B & \textbf{1.82} & \textbf{9.51} \\
\bottomrule
\end{tabular}
\end{table}

\subsection{Ablation Study}

We ablate the two-stage training and examine the rejection behavior of our draft path.

\paragraph{Two-stage training.}
Table~\ref{tab:ablation_two_stage} compares the final \METHOD{} checkpoint with the Stage~1 checkpoint from which Stage~2 starts. At $T=0$, Stage~2 raises the mean acceptance length from 7.15 to 7.88 and the mean speedup from $4.89\times$ to $5.47\times$. It improves both metrics on all seven tasks, with acceptance-length gains ranging from 7.5\% on GSM8K to 13.5\% on HumanEval. This implies that conditioning later positions on the draft's own proposals during training, as in verification, improves acceptance beyond what teacher-forced training in Stage~1 achieves. With Stage~1 alone, \METHOD{} already exceeds DFlash in mean acceptance length (7.15 vs.\ 6.43) and mean speedup ($4.89\times$ vs.\ $4.75\times$) with far fewer trainable parameters (289.7M vs.\ 1.05B).

\begin{table}[t]
\centering
\caption{Ablation of two-stage training on Qwen3-8B at $T=0$. Speedup over AR decoding and acceptance length $\tau$ are measured as in Table~\ref{tab:inference_speedup}. Stage~1 is the checkpoint of the same training run before Stage~2, and Stage~1 + Stage~2 is the final \METHOD{} checkpoint in Table~\ref{tab:inference_speedup}.}
\label{tab:ablation_two_stage}
\small
\setlength{\tabcolsep}{4pt}
\begin{tabular}{@{}llcccc@{}}
\toprule
\multicolumn{2}{@{}l}{\multirow{3}{*}{\textbf{Task}}} &
\multicolumn{2}{c}{\textbf{Stage~1}} &
\multicolumn{2}{c}{\textbf{Stage~1 + Stage~2}} \\
\multicolumn{2}{@{}l}{} &
\multicolumn{2}{c}{(20K steps)} &
\multicolumn{2}{c}{(20K + 10K steps)} \\
\cmidrule(lr){3-4}
\cmidrule(lr){5-6}
\multicolumn{2}{@{}l}{} & Speedup & $\tau$ & Speedup & $\tau$ \\
\midrule
\multirow{3}{*}{\textsc{Math}}
& GSM8K     & $6.35\times$ & 8.85 & $\boldsymbol{6.89\times}$ & \textbf{9.51} \\
& MATH-500  & $5.79\times$ & 8.55 & $\boldsymbol{6.64\times}$ & \textbf{9.45} \\
& AIME 2025 & $4.93\times$ & 7.43 & $\boldsymbol{5.38\times}$ & \textbf{8.23} \\
\midrule
\multirow{3}{*}{\textsc{Code}}
& HumanEval & $4.76\times$ & 6.69 & $\boldsymbol{5.66\times}$ & \textbf{7.59} \\
& MBPP      & $4.59\times$ & 6.09 & $\boldsymbol{5.18\times}$ & \textbf{6.80} \\
& LCB       & $5.19\times$ & 7.82 & $\boldsymbol{5.73\times}$ & \textbf{8.44} \\
\midrule
\textsc{Chat}
& MT-Bench  & $2.62\times$ & 4.65 & $\boldsymbol{2.82\times}$ & \textbf{5.14} \\
\midrule
\multicolumn{2}{@{}l}{\textsc{Avg.}}
          & $4.89\times$ & 7.15 & $\boldsymbol{5.47\times}$ & \textbf{7.88} \\
\bottomrule
\end{tabular}
\end{table}

\begin{figure}[t]
    \centering
    \includegraphics[width=\columnwidth]{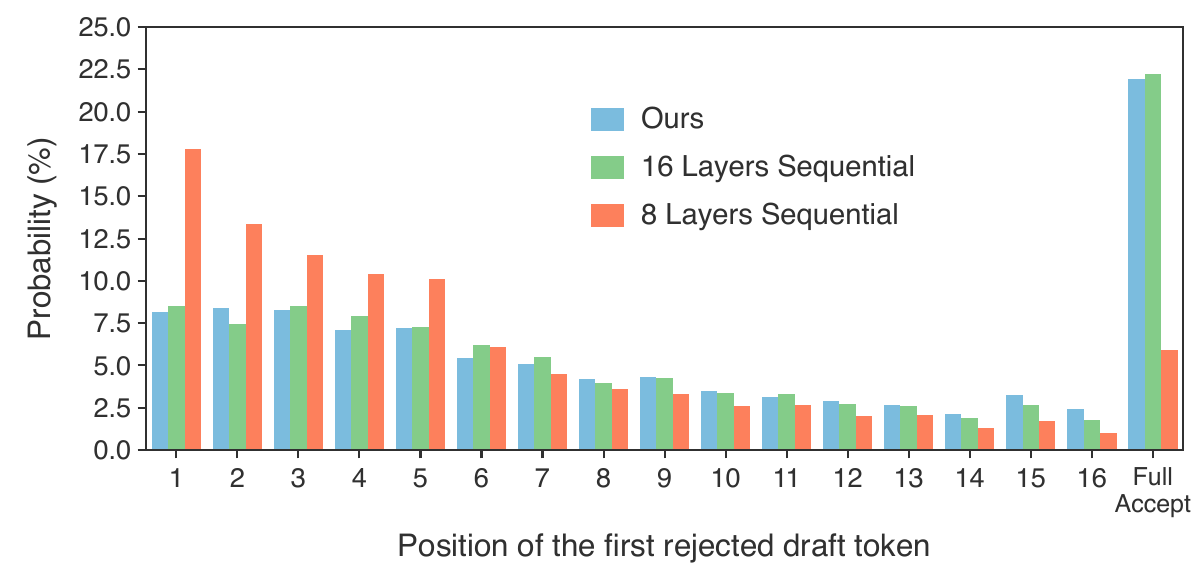}
    \vspace{-0.7cm}
    \caption{First-rejection positions across verification rounds for Qwen3-8B draft paths on GSM8K at $T=0$. ``Ours'' executes 16 attention and eight FFN sublayers, versus 8- and 16-layer full paths. Positions 1--16 index draft proposals. ``Full Accept'' means that all 16 proposals match the verifier.}
    \label{fig:rejected_position}
\end{figure}

\paragraph{Rejection-position analysis.}
Figure~\ref{fig:rejected_position} examines where draft proposals first disagree with the verifier. The eight-layer full path encounters its first rejection within the first four positions in 53.1\% of verification rounds, compared with 31.9\% for \METHOD{} and 32.4\% for the 16-layer full path. Thus, with the same number of FFNs as the eight-layer full path, \METHOD{} exhibits fewer early rejections, with a first-rejection distribution close to that of the 16-layer full path. Early rejection leaves most of the prediction window unused because verification commits only the matching prefix.

\section{Conclusions}
\label{sec_conclusion}

We presented \METHOD{}, which serves AR generation, standalone diffusion, and self-speculative decoding from one frozen AR backbone with switchable low-rank adapters. This design follows our finding that low-rank training recovers most of the performance of two diffusion models converted from AR checkpoints, even when direct SVD projection performs poorly. For fast drafting, \METHOD{} uses a shallow path that skips layers, skips the FFN in every other retained layer, and reuses the context cache of the full AR model. The frozen AR model verifies every draft, so self-speculative decoding preserves its greedy outputs and its scores on all eight benchmarks. On Qwen3-8B, \METHOD{} speeds up the decode phase by $5.47\times$ on average over greedy AR decoding and outperforms EAGLE-3 and DFlash in mean acceptance length and speedup at both temperatures. In standalone diffusion mode, it averages 70.7, within 2.8 points of its AR mode and above the 69.9 eight-task mean computed from the reported diffusion-mode scores of Nemotron-Labs-Diffusion.

\bibliography{iclr2027_conference}
\bibliographystyle{mlsys2025}

\clearpage

\appendix
\section{Experiment Setup}
\label{app:setup}

\paragraph{Models.}
The target model is Qwen3-8B (36 layers).
The draft is the same model with a LoRA adapter, switched on for drafting and off for verification, so the verifier is the unmodified Qwen3-8B.
Our draft executes the eight layer pairs $(20,21),\ldots,(34,35)$ in sequence and skips the FFNs of layers $20,22,\ldots,34$, giving 16 attention and eight FFN sublayers.
As a reference, a full-depth draft runs all 36 layers.

\paragraph{Training.}
Both drafts are trained on conversations (math, code, STEM, chat, and instruction following) whose responses were generated by Qwen3-8B.
The prompts were decontaminated against the evaluation benchmarks.
The conversations are packed into 2048-token sequences.
Table~\ref{tab:setup-hparams} lists the hyperparameters. The \METHOD{} self-speculative results in Tables~\ref{tab:benchmark_instruct_qwen3} and~\ref{tab:inference_speedup} use the 16-layer draft trained for 20,000 Stage~1 steps and 10,000 Stage~2 steps. The standalone diffusion results in Table~\ref{tab:benchmark_instruct_qwen3} additionally use LoRA modules and normalization copies trained in the previously skipped layers, with the backbone and existing adaptation parameters frozen. Each decoder layer has one adapter, and standalone diffusion enables all layer adapters. These 20 layers execute in full, while the eight layer pairs retain the same FFN skipping, giving 36 attention and 28 FFN sublayers.

\paragraph{Single-layer diagnostic evaluation.}
We use lossless greedy speculative decoding: the draft proposes 16 tokens per round, and the verifier accepts the longest matching prefix plus one token.
All outputs are identical to greedy decoding of Qwen3-8B.
We report the accepted length $\tau$, the mean number of tokens committed per round, on the first 100 GSM8K test questions.
Evaluation is 0-shot with the Qwen3 chat template, at most 2048 new tokens, and batch size 1 on one H200 GPU.

\begin{table}[!ht]
  \centering
  \footnotesize
  \setlength{\tabcolsep}{3pt}
  \renewcommand{\arraystretch}{1.1}
  \caption{Training configurations for the 16-layer draft and 36-layer full-depth reference on Qwen3-8B.}
  \label{tab:setup-hparams}
  \resizebox{\columnwidth}{!}{%
  \begin{tabular}{lcc}
    \toprule
    & \makecell{Ours\\(FFN skipping)} & Full-depth \\
    \midrule
    Draft layers & 16 & 36 \\
    LoRA rank / $\alpha$ / dropout & \multicolumn{2}{c}{256 / 128 / 0.05} \\
    LoRA targets & \multicolumn{2}{c}{\makecell{attention, FFN,\\embedding, LM head}} \\
    Trainable normalization & \multicolumn{2}{c}{RMSNorm parameter copies} \\
    Anchors / block size & \multicolumn{2}{c}{64 / 16} \\
    Optimizer & \multicolumn{2}{c}{AdamW} \\
    Learning rate (Stage~1) & \multicolumn{2}{c}{\makecell{$5\times10^{-4}$, constant\\300 warm-up steps}} \\
    Learning rate (Stage~2) & \multicolumn{2}{c}{\makecell{$1\times10^{-4}$, constant\\100 warm-up steps}} \\
    Global batch & \multicolumn{2}{c}{256 $\times$ 2048 tokens} \\
    Training budget & \multicolumn{2}{c}{\makecell{20000 steps (Stage~1)\\10000 steps (Stage~2)}} \\
    Precision & \multicolumn{2}{c}{BF16, DeepSpeed ZeRO-2} \\
    Hardware & \multicolumn{2}{c}{4 $\times$ H200 141GB} \\
    \bottomrule
  \end{tabular}%
  }
\end{table}

\begin{table*}[t]
  \centering
  \small
  \setlength{\tabcolsep}{3.5pt}
  \caption{Single-layer omission from the fixed full-depth draft on the first 100 GSM8K test questions, without retraining. $\Delta\tau$ is the change from the no-skip acceptance length of 7.037. Ret.\ is the retained percentage. Bold marks losses greater than 10\%.}
  \label{tab:single-layer-skip}
  \begin{tabular}{rrrr@{\hspace{12pt}}rrrr@{\hspace{12pt}}rrrr}
    \toprule
    Layer & $\tau$ & $\Delta\tau$ & Ret.\,(\%) & Layer & $\tau$ & $\Delta\tau$ & Ret.\,(\%) & Layer & $\tau$ & $\Delta\tau$ & Ret.\,(\%) \\
    \midrule
    \textbf{0} & \textbf{4.074} & \textbf{$-$2.963} & \textbf{57.9} & 12 & 7.018 & $-$0.019 & 99.7 & 24 & 6.501 & $-$0.536 & 92.4 \\
    1 & 6.966 & $-$0.071 & 99.0 & 13 & 6.991 & $-$0.046 & 99.3 & 25 & 6.440 & $-$0.597 & 91.5 \\
    2 & 7.009 & $-$0.028 & 99.6 & 14 & 6.982 & $-$0.055 & 99.2 & 26 & 6.767 & $-$0.270 & 96.2 \\
    3 & 7.011 & $-$0.026 & 99.6 & 15 & 6.954 & $-$0.083 & 98.8 & 27 & 6.567 & $-$0.470 & 93.3 \\
    4 & 7.002 & $-$0.035 & 99.5 & 16 & 6.973 & $-$0.064 & 99.1 & 28 & 6.620 & $-$0.417 & 94.1 \\
    5 & 6.975 & $-$0.062 & 99.1 & 17 & 6.861 & $-$0.176 & 97.5 & 29 & 6.474 & $-$0.563 & 92.0 \\
    6 & 7.016 & $-$0.021 & 99.7 & 18 & 6.909 & $-$0.128 & 98.2 & 30 & 6.456 & $-$0.581 & 91.7 \\
    7 & 7.000 & $-$0.037 & 99.5 & 19 & 6.741 & $-$0.296 & 95.8 & 31 & 6.439 & $-$0.598 & 91.5 \\
    8 & 7.030 & $-$0.007 & 99.9 & 20 & 6.741 & $-$0.296 & 95.8 & \textbf{32} & \textbf{6.023} & \textbf{$-$1.014} & \textbf{85.6} \\
    9 & 6.982 & $-$0.055 & 99.2 & 21 & 6.691 & $-$0.346 & 95.1 & \textbf{33} & \textbf{5.980} & \textbf{$-$1.057} & \textbf{85.0} \\
    10 & 6.982 & $-$0.055 & 99.2 & 22 & 6.699 & $-$0.338 & 95.2 & \textbf{34} & \textbf{5.207} & \textbf{$-$1.830} & \textbf{74.0} \\
    11 & 7.011 & $-$0.026 & 99.6 & 23 & 6.575 & $-$0.462 & 93.4 & \textbf{35} & \textbf{4.652} & \textbf{$-$2.385} & \textbf{66.1} \\
    \bottomrule
  \end{tabular}
\end{table*}

\subsection{Diffusion Training for Low-Rank Refinement}
\label{sec:diffusion_training}

For the low-rank refinement experiments in Section~\ref{sec:low_rank}, we train the SVD-initialized low-rank factors and separate normalization copies on 0.3B tokens spanning code, mathematics, and chat, keeping all original AR parameters frozen. We use complementary-mask training with two corrupted views of each sequence, following Fast-dLLM v2~\citep{wu2025fastdllmv2}.
Let $\mathcal{R}(x)$ denote the supervised response positions of a training sequence $x$, excluding prompt and padding tokens.
We sample a masked subset
\[
M_0(x)\subseteq\mathcal{R}(x)
\]
using the corruption procedure and construct its complement,
\[
M_1(x)=\mathcal{R}(x)\setminus M_0(x).
\]

For each view, we process the corrupted sequence alongside a clean copy.
The noisy stream attends bidirectionally within each corrupted block and to clean representations from preceding blocks.
The clean stream attends within its current block and to preceding clean blocks.
We retain the AR model's next-token alignment, so the logits at position $i-1$ predict $x_i$.

Let $\phi$ denote the trainable adaptation parameters and
$z_{\phi,i-1}^{(v)}(x)$ the logits that predict $x_i$ in view $v$.
For a batch $\mathcal{B}$, the masked-token loss is
\begin{equation}
\begin{aligned}
\mathcal{L}_{\mathrm{diffusion}}
={}&-\mathbb{E}_{\mathcal{B},M_0}\left[
\frac{1}{Z_{\mathcal{B}}}
\sum_{x\in\mathcal{B}}
\sum_{v\in\{0,1\}}
\sum_{i\in M_v(x)}\right.
\\
&\left.\qquad
\log\left[
\operatorname{softmax}
\left(z_{\phi,i-1}^{(v)}(x)\right)
\right]_{x_i}
\right],
\end{aligned}
\label{eq:diffusion_loss}
\end{equation}
where
\[
Z_{\mathcal{B}}
=
\sum_{x\in\mathcal{B}}|\mathcal{R}(x)|
\]
is the number of supervised tokens in the batch.

The complementary masks ensure that each supervised token contributes exactly one loss term across the two views.
This objective averages these terms over the supervised tokens without inverse masking-probability weighting.
Section~\ref{sec:shallow_training} defines the shallow draft objective in Eq.~\ref{eq:anchor_training}.

\subsection{Evaluation Metrics and Inference Settings}
\label{app:evaluation_settings}

\paragraph{Evaluation metrics.}
We report strict prompt-level accuracy for IFEval, pass@1 for HumanEval and MBPP, and answer accuracy for MATH-500 and GSM8K. For decoding efficiency, we report throughput in tokens per second (TPS), speedup over AR decoding of the same target model at the matching temperature, and average acceptance length ($\tau$). Acceptance length counts the tokens committed per verification round, including the additional token generated by the AR verifier.

\paragraph{Standalone diffusion settings.}
Standalone diffusion disables thinking and uses greedy token selection ($T=0$). With the confidence threshold set to $0.9$, each denoising iteration commits the most probable token at every masked position whose confidence exceeds the threshold, or at the most confident position if none does.

\paragraph{Controlled decoding-speed comparison.}
The comparison in Table~\ref{tab:inference_speedup} evaluates AR, EAGLE-3, DFlash, and \METHOD{} using the same Qwen3-8B target, prompts, and generation limits within each temperature setting. All methods run on a single NVIDIA H200 GPU with batch size 1 and BF16 precision. We report greedy decoding at $T=0$ and stochastic sampling at $T=1$. The stochastic setting uses $\mathrm{top\_p}=1$ and disables top-$k$ truncation ($\mathrm{top\_k}=0$), matching the unrestricted target sampler in the released DFlash implementation~\citep{chen2026dflash}. Each speedup uses the AR baseline measured at the same temperature.

\paragraph{Stochastic verification.}
At $T=1$, \METHOD{} generates draft tokens greedily, while the verifier samples target tokens from the full temperature-scaled softmax distribution without top-$p$ or top-$k$ truncation. Verification accepts the longest draft prefix matching these target samples. At the first mismatch, it appends the sampled target token; if all proposals match, it appends the final target sample as an additional token, subject to EOS and the generation limit. This follows the sample-and-match procedure in the released DFlash reference implementation. EAGLE-3 uses the same target temperature and sampling filters.

\paragraph{Compilation and CUDA graphs.}
All methods use a common PyTorch framework with matched policies for \texttt{torch.compile} and manually managed CUDA graphs. We capture model computation and method-specific GPU decoding operations within each decode cycle, using a shared 128-token KV-length bucketing policy.

\paragraph{Timing protocol.}
We prepare all graphs before measurement. Timed generation excludes prefill, compilation, graph capture, and warmup, and we verify that neither compilation nor graph capture occurs during measurement. The speedups therefore describe the decoding phase. Acceptance lengths and speedups in Table~\ref{tab:inference_speedup} use the same final execution configuration.

\paragraph{\METHOD{}-specific kernels.}
We additionally optimize kernels for \METHOD{}'s KV sharing structure. These architecture-specific kernels are used alongside the common compilation and CUDA graph policies.

\section{Sensitivity of the Draft to Skipping a Single Layer}
\label{app:single-layer-skip}

\begin{table*}[t]
\centering
\small
\setlength{\tabcolsep}{5pt}
\caption{Task-level scores (\%) after training-free SVD projection of AR-to-diffusion updates. Columns give the approximation rank. Full diffusion is the uncompressed reference. Average is the unweighted mean of HumanEval and MBPP pass@1 and GSM8K and MATH-500 accuracy.}
\label{tab:svd_projection}
\resizebox{\textwidth}{!}{%
\begin{tabular}{llrrrrrrr}
\toprule
Model & Task & $r=64$ & $r=128$ & $r=256$ & $r=512$ & $r=1024$ & $r=2048$ & Full diffusion \\
\midrule
\multirow{5}{*}{Fast-dLLM v2 1.5B} 
 & HumanEval & 26.8 & 31.1 & 32.3 & 37.8 & 40.9 & 45.1 & 42.7 \\
 & MBPP      & 36.0 & 41.0 & 43.1 & 43.9 & 46.0 & 46.3 & 47.4 \\
 & GSM8K     & 51.9 & 59.1 & 63.2 & 65.7 & 65.7 & 66.3 & 65.6 \\
 & MATH-500   & 21.6 & 29.2 & 33.8 & 38.2 & 37.2 & 38.4 & 36.2 \\
 & Average   & 34.1 & 40.1 & 43.1 & 46.4 & 47.5 & 49.0 & 48.0 \\
\midrule
\multirow{5}{*}{Fast-dLLM v2 7B} 
 & HumanEval & 50.6 & 59.1 & 62.8 & 59.8 & 63.4 & 59.8 & 61.6 \\
 & MBPP      & 54.2 & 58.9 & 61.4 & 61.4 & 61.1 & 61.4 & 61.4 \\
 & GSM8K     & 76.3 & 77.4 & 85.1 & 80.9 & 86.6 & 86.4 & 84.9 \\
 & MATH-500   & 52.6 & 56.4 & 57.4 & 58.4 & 61.4 & 63.0 & 59.2 \\
 & Average   & 58.4 & 62.9 & 66.7 & 65.1 & 68.1 & 67.6 & 66.8 \\
\midrule
\multirow{5}{*}{OPDLM 8B} 
 & HumanEval & 37.8 & 46.3 & 49.4 & 51.8 & 56.1 & 57.9 & 53.1 \\
 & MBPP      & 45.8 & 47.4 & 50.5 & 47.4 & 49.2 & 50.0 & 49.5 \\
 & GSM8K     & 84.8 & 87.8 & 87.4 & 88.5 & 88.3 & 87.3 & 87.8 \\
 & MATH-500   & 68.6 & 70.6 & 70.6 & 74.0 & 70.6 & 73.4 & 73.4 \\
 & Average   & 59.3 & 63.0 & 64.5 & 65.4 & 66.1 & 67.2 & 66.0 \\
\midrule
\multirow{5}{*}{Dream-7B-Base} 
 & HumanEval & 0.0 & 0.0 & 0.0 & 0.0 & 0.0 & 18.3 & 56.7 \\
 & MBPP      & 0.0 & 0.0 & 0.0 & 0.0 & 0.0 & 10.9 & 56.2 \\
 & GSM8K     & 0.0 & 0.0 & 0.0 & 1.5 & 4.0 & 57.9 & 74.8 \\
 & MATH-500   & 0.0 & 0.0 & 0.0 & 0.0 & 1.4 & 20.6 & 32.9 \\
 & Average   & 0.0 & 0.0 & 0.0 & 0.4 & 1.4 & 26.9 & 55.2 \\
\midrule
\multirow{5}{*}{Efficient-DLM 4B} 
 & HumanEval & 0.0 & 1.2 & 6.1 & 31.1 & 53.7 & 56.7 & 62.8 \\
 & MBPP      & 0.0 & 5.8 & 5.8 & 23.3 & 57.7 & 57.7 & 55.0 \\
 & GSM8K     & 2.3 & 18.7 & 52.2 & 74.5 & 82.9 & 83.5 & 87.0 \\
 & MATH-500   & 3.0 & 11.4 & 29.4 & 43.8 & 48.2 & 48.2 & 49.4 \\
 & Average   & 1.3 & 9.3 & 23.4 & 43.2 & 60.6 & 61.5 & 63.5 \\
\midrule
\multirow{5}{*}{Efficient-DLM 8B} 
 & HumanEval & 0.0 & 0.0 & 1.2 & 1.8 & 17.1 & 56.1 & 65.9 \\
 & MBPP      & 0.0 & 0.0 & 0.0 & 1.2 & 24.6 & 58.2 & 60.6 \\
 & GSM8K     & 0.2 & 0.7 & 1.2 & 19.6 & 59.2 & 84.1 & 86.4 \\
 & MATH-500   & 0.0 & 0.0 & 0.0 & 5.8 & 28.2 & 50.8 & 51.2 \\
 & Average   & 0.1 & 0.2 & 0.6 & 7.1 & 32.3 & 62.3 & 66.0 \\
\bottomrule
\end{tabular}%
}
\vspace{3pt}
\begin{minipage}{\textwidth}
\footnotesize
\end{minipage}
\end{table*}

\begin{table*}[!t]
\centering
\caption{Rank-128 SVD projection before and after refining low-rank factors and normalization copies on 0.3B tokens. Full diffusion is the uncompressed reference. Scores (\%) are GSM8K and MATH-500 accuracy and HumanEval and MBPP pass@1.}
\label{tab:svd_refinement}
\resizebox{\linewidth}{!}{%
\begin{tabular}{lccccc}
\toprule
\textbf{Model}
& \textbf{Task}
& \textbf{Rank}
& \textbf{SVD Only}
& \textbf{SVD + Refinement}
& \textbf{Full diffusion} \\
\midrule
Dream-7B-Base & GSM8K & 128 & 0.0 & 73.8 & 74.8 \\
Dream-7B-Base & MATH-500 & 128 & 0.0 & 32.0 & 32.9 \\
Dream-7B-Base & HumanEval & 128 & 0.0 & 55.5 & 56.7 \\
Dream-7B-Base & MBPP & 128 & 0.0 & 55.0 & 56.2 \\
\midrule
Efficient-DLM 8B & GSM8K & 128 & 0.7 & 85.1 & 86.4 \\
Efficient-DLM 8B & MATH-500 & 128 & 0.0 & 49.0 & 51.2 \\
Efficient-DLM 8B & HumanEval & 128 & 0.0 & 62.8 & 65.9 \\
Efficient-DLM 8B & MBPP & 128 & 0.0 & 58.2 & 60.6 \\
\bottomrule
\end{tabular}%
}
\vspace{3pt}
\begin{minipage}{\linewidth}
\end{minipage}
\end{table*}

To see which layers the draft can drop, we take the full-depth draft, whose LoRA adapter was trained with all 36 layers of Qwen3-8B, and remove exactly one decoder layer from its forward pass at inference time, without any retraining.
Each retained layer still reads its own slot of the verifier's KV cache, so removing a layer changes only the residual trajectory of the draft.
The verifier is unchanged: the full 36-layer model with the adapter disabled.
We follow the single-layer diagnostic protocol in Appendix~\ref{app:setup}, using the first 100 GSM8K test questions, greedy decoding, 16 draft predictions per round, and context KV from the verifier.
We report the accepted length $\tau$, the mean number of tokens committed per draft--verify round.
Without skipping, the draft reaches $\tau = 7.037$.
Decoding is lossless, and the generated outputs of all 36 runs are identical to those of the no-skip run.

Figure~\ref{fig:layer_analysis}(a) and Table~\ref{tab:single-layer-skip} show the results.
Skipping any one of layers 1--16 costs at most 1.2\% of $\tau$, and skipping one of layers 17--31 costs 1.8--8.5\%.
Only five individual omissions reduce $\tau$ by more than 10\%. Skipping layer 0 retains 57.9\% of the no-skip acceptance length, while skipping one of layers 32--35 retains 66.1--85.6\%.
Sensitivity is generally greater in deeper layers, with nonmonotonic variation.
Excluding layer 0, which directly receives the token embeddings, the final layers are the most sensitive. This pattern is consistent with concentrating window computation in deeper layers. We did not use these GSM8K test-set diagnostics to select the retained layer set.
These measurements characterize single-layer omission from a fixed full-depth-trained adapter. They do not determine the effect of jointly removing layers and retraining. Figure~\ref{fig:layer_analysis}(b) separately evaluates trained shallow paths.

\section{Detailed Results of Training-Free SVD Projection}
\label{app:svd_projection}

Table~\ref{tab:svd_projection} reports task-level results for the rank sweep in Section~\ref{sec:low_rank} and Figure~\ref{fig:svd_analysis}. All projected models are evaluated without additional training.

\subsection{Low-Rank Refinement after SVD Initialization}
\label{app:svd_refinement}
Table~\ref{tab:svd_refinement} compares direct SVD projection, subsequent optimization of the low-rank factors, and the full diffusion reference. This complements the training-free rank sweep in Table~\ref{tab:svd_projection}.

\end{document}